\pdfoutput=1
\documentclass{l4dc2027}

\title[Tracking in a Soft Robot with Learned Koopman Controllers]{Tracking in a Pneumatic Soft Robot with Learned Koopman Controllers: An Experimental Comparison}
\usepackage{times}
\usepackage{import}
\usepackage{siunitx}
\usepackage{bm}
\usepackage{tikz}
\usetikzlibrary{arrows.meta,decorations.pathreplacing}
\usepackage{pgfplots}
\usepackage{colortbl}
\usepackage{multirow}
\usepgfplotslibrary{groupplots}
\pgfplotsset{compat=1.18}
\let\vec\bm
\newcommand{\matr}[1]{\bm{#1}}

\author{%
 \Name{Nikola Velimirovi\'c} \Email{velimirovic@iams.uni-stuttgart.de}\\
 \Name{Victoria {Freiin von Schlotheim}} \Email{victoriafreiin@vonschlotheim.de}\\ 
 \addr Institute for Adaptive Mechanical Systems, University of Stuttgart, Germany
 \AND
 \Name{Andrea Iannelli} \Email{iannelli@ist.uni-stuttgart.de}\\
 \addr Institute for Systems Theory and Automatic Control, University of Stuttgart, Germany
 \AND
 \Name{C. David Remy} \Email{remy@iams.uni-stuttgart.de}\\
 \addr Institute for Adaptive Mechanical Systems, University of Stuttgart, Germany
}

\begin{document}

\pagenumbering{roman}
\thispagestyle{empty}

\vspace*{6mm}

\begin{center}
    This preprint was submitted for publication in the \textit{9th Annual Learning for Dynamics and Control Conference (L4DC 2027)}.\\[3mm]
    First submission: 13 November 2026\\[3mm]
    \href{https://l4dc2027.control.ee.ethz.ch/}{https://l4dc2027.control.ee.ethz.ch/}
\end{center}

\vspace*{\fill}

\clearpage
\pagenumbering{arabic}

\maketitle

\begin{abstract}%
 Learned Koopman models are a common way to bring linear control tools to nonlinear systems.
In this paper, we introduce an extension to a Koopman LQR framework and evaluate its efficacy in trajectory-tracking tasks for a pneumatic soft parallel robot driven by three McKibben muscles.
To this end, we combined a fixed-gain LQR with a learned nonlinear feedforward, and tuned the LQR weights by Bayesian optimization on the robot. 
The controller was based on a learned delay-embedded Koopman model and a nonlinear static inverse model with radial basis functions.
This controller was experimentally compared against a Koopman MPC on the same learned models, a reference Koopman LQR with linear feedforward, and a pure feedforward controller.
On 12 held-out trajectories that were not used for tuning, the controller tracked as accurately as the Koopman MPC, with a mean position RMSE of \qty{1.11}{\milli\metre} against \qty{1.20}{\milli\metre}.
Yet, since no online optimization was performed, computational effort was only one tenth of that of the Koopman MPC.
\end{abstract}


\section{Introduction}
\label{sec:introduction}

Accurate trajectory tracking for pneumatic soft robots is challenging, as first-principles models are difficult to obtain \citep{armanini2023soft,cen2026sscak}.
This is primarily due to the continuous nature of their deformation, which cannot be accurately described by a low number of rigid-joint coordinates \citep{dellasantina2023model}.
Furthermore, the muscles-like actuators that drive this deformation typically exhibit nonlinear force-deformation-pressure relationships \citep{chou1996measurement,tondu2000modeling}, while the soft materials used introduce hysteretic behavior \citep{bruder2021data,chen2026decoupled}.
These challenges have motivated data-driven approaches, in which models are identified directly from the measured dynamics of the robot.
From a control perspective, Koopman lifting is a particularly promising approach, as it enables the identification of a \textit{linear} model in a lifted state space defined by nonlinear lifting functions \citep{williams2015data,strasser2026overview}.

Two approaches exploit this linear structure for the control of soft robots \citep{shi2026koopman}.
Koopman MPC was pioneered for pneumatic soft arms by \citet{bruder2019modeling,bruder2021data,bruder2021koopman}, with subsequent work refining the underlying model \citep{wang2023improved,bruder2025koopman,lv2025multisegment,chen2026decoupled}.
Koopman LQR avoids the online optimization required by MPC by applying a fixed feedback gain, which, however, can result in steady-state error.
\citet{haggerty2023control} reduced this error on two pneumatic arms using a static feedforward term.
This term is linear in the reference and is defined by a single matrix fitted to step inputs.
It was found to dominate the control input at low speeds and small deflections.
In comparison, MPC achieves higher accuracy, whereas LQR stands out for its significantly lower computational cost.

In our work, we seek to increase the accuracy of LQR in the data-driven control of soft robotic systems while maintaining its computational advantage.
To this end, we first improve upon the linear feedforward term in Koopman LQR by learning a nonlinear static inverse model from outputs measured at static inputs.
This static inverse model of the pneumatic arm is based on a ridge regression on radial basis functions (RBF), similar to that of \citet{habich2023learning}.
Second, we employ Bayesian optimization on the robot to tune the LQR weighting matrices \citep{marco2016automatic}, using an objective function that penalizes tracking error and control input chatter.
This becomes necessary, as the LQR weights act on a lifted, delay-embedded state whose components have no direct physical meaning, while poorly chosen weights can lead to excessive input chatter.

We term the resulting controller \textbf{nLQR}, reflecting its nonlinear feedforward term, and systematically compare it against three benchmarks:
\textbf{kMPC}, a Koopman MPC based on the same learned models;
\textbf{rLQR}, a reference LQR following \citet{haggerty2023control}, but incorporating six delayed states and replacing the linear feedforward with an affine one; 
and \textbf{FF}, a controller consisting solely of the feedforward term.
The comparison is conducted on a pneumatic soft parallel robot driven by three McKibben muscles and covers 14 reference trajectories at two speeds, with five repetitions each. All models are learned from data collected on the robot during a single session, and all tracking results are obtained from physical experiments rather than simulations.

The remainder of this paper is structured as follows:
\sectionref{sec:robot} describes the robot, its real-time hardware and its input constraints;
\sectionref{sec:control} presents the Koopman model, nLQR and the comparison controllers;
\sectionref{sec:experiments} presents the datasets, settings and test protocol;
\sectionref{sec:results} reports the tracking accuracy, the component analysis and the computation time;
finally, \sectionref{sec:discussion} discusses the findings and limitations and concludes the study.

\section{Robotic System}
\label{sec:robot}

\subsection{Design, Sensing and Real-Time Hardware}
\label{sec:robot-design}
The soft robotic arm has a length of \qty{320}{\milli\metre} and consists of a flexible link made from a steel core wire (diameter \qty{1}{\milli\metre}).
Suspended vertically from a frame on one end, it moves an end-effector on the other, whose planar position $\vec{x} \in \mathbb{R}^2$ is to be controlled.
This flexible core is surrounded by three McKibben-type pneumatic muscles that contract when they receive a pressure input $\vec{u} \in \mathbb{R}^3$ (\figureref{fig:robot}). 
As the muscles are mounted at a constant distance from the core, their contraction leads to a bending deformation of the core, which in turn moves the end-effector laterally.

\begin{figure}[t]
  \floatconts
    {fig:robot}
    {\caption{Pneumatic soft parallel robot.
    A)~The robot in its enclosure.
    B)~CAD rendering of the design with a semi-transparent foam casing, showing the embedded McKibben muscles and the core wire.
    The three wire-draw encoder cables are attached to the end-effector.
    }}
    {{\small\def\svgwidth{\linewidth}%
      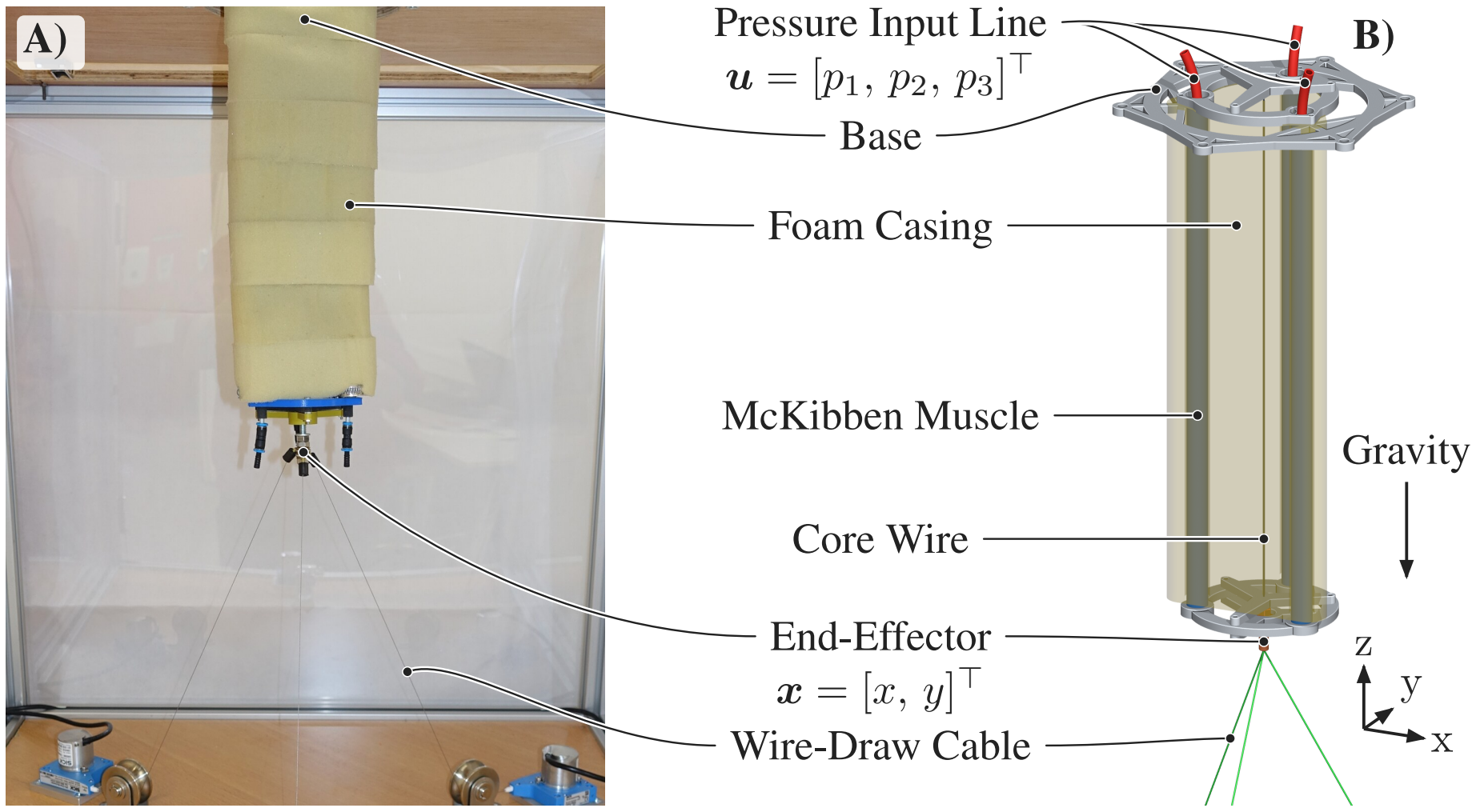}%
     \par\vspace{-\baselineskip}}
\end{figure}

Each muscle is custom made from a natural rubber hose (inner diameter \qty{8}{\milli\metre}, outer diameter \qty{13}{\milli\metre}), which is cut to a common length and embedded in an inextensible braided sleeve (Helagaine HLB).
At each end, a SLS-printed polypropylene hose adapter is inserted into the hose and fixed with a steel hose clamp.
The muscles and core are surrounded by a foam casing, made from a stack of seven low-resilience polyurethane foam prisms.
These prisms are threaded one by one over the core wire and the muscles.
In addition to ensuring a constant distance of \qty{40}{\milli\metre} between the core and the muscles, they help to damp out high-frequency oscillations.
Each prism has the cross-section of an equilateral triangle with sides of \qty{120}{\milli\metre} and a height of \qty{45}{\milli\metre}.
FDM-printed PETG mounts fix the arm to the top of the enclosure and carry the end-effector at its lower end.

Three pressure regulators (Festo VPPM-6F) set the muscle pressures, while three wire-draw encoders (SICK MRA) measure the end-effector position by trilateration, with a resolution of \qty{0.06}{\milli\metre}.
One high-performance PC (Intel Core Ultra 7 265K, 64 GB RAM, Win11) runs the controllers in MATLAB and hosts a Beckhoff TwinCAT PLC, which connects to the regulators and encoders.
In a \qty{1}{\milli\second} loop, the PLC exchanges data over EtherCAT with three incremental encoder terminals (EL5101) and an analog output terminal (EL4004), which commands the regulators.
MATLAB reads the encoder counts and writes the pressures through the PLC over ADS, at a control rate of \qty{30}{\hertz}.
A software timer in MATLAB sets this rate, so the control loop itself does not run in the PLC real-time task.

\subsection{Input Constraints}
\label{sec:constraints}
The robot accepts only pressures from the convex admissible set ${\mathcal{U} = \{\vec{u} \in [0, \bar{p}]^3 : \vec{1}^\top \vec{u} \le 2\bar{p}\}}$.
The input $\vec{u}$ is in \unit{bar} (atmospheric).
The upper bound $\bar{p} = \qty{2.5}{bar}$ protects the muscles from damage, while the summed bound of $2\bar{p} = \qty{5}{bar}$ prevents simultaneous high pressures in all three muscles, which might result in buckling of the core wire.
The projection $\vec{u}^\mathrm{a} = \Pi(\vec{u}) \in \mathcal{U}$ maps a commanded pressure $\vec{u}$ to an admissible pressure $\vec{u}^\mathrm{a}$: it clips the pressure to the box and, if the clipped pressures sum to more than $2\bar{p}$, scales them toward \qty{0}{bar} onto the plane $\vec{1}^\top \vec{u} = 2\bar{p}$.

\section{Controller Design}
\label{sec:control}

To track planar reference trajectories, we learn two kinds of models and build four controllers on them.
At each step $k$, a controller reads the end-effector position $\vec{x}_k$ and the sampled reference $\vec{r}_k$ and commands a pressure $\vec{u}_k$.
The robot receives the admissible pressure $\vec{u}^\mathrm{a}_k = \Pi(\vec{u}_k) \in \mathcal{U}$.%

\subsection{Modeling}
\label{sec:models}

To predict the motion of the robot, we fit a Koopman model which is linear in a lifted and delay-embedded state.
We lift the measured position with $\vec{\phi} : \mathbb{R}^2 \to \mathbb{R}^p$, which holds $p$ functions of the position.
To account for inertial dynamics, as well as the dynamics of the pressure regulators and muscles, we add the last $d$ lifted positions and the last $d$ applied pressures to the state,
\begin{equation}
  \vec{z}_k = [\vec{\phi}(\vec{x}_{k-d})^\top, \dots, \vec{\phi}(\vec{x}_k)^\top, (\vec{u}^\mathrm{a}_{k-d})^\top, \dots, (\vec{u}^\mathrm{a}_{k-1})^\top]^\top \in \mathbb{R}^{(d+1)p + dm},
  \label{eq:delay-state}
\end{equation}
with $m = 3$ pressures.
This state holds only values that are known when the controller commands $\vec{u}_k$.
We normalize each entry of the state and of the applied pressures with its mean and standard deviation in the training data:
\begin{equation}
  \hat{\vec{z}}_k = (\matr{\Sigma}^\mathrm{K}_z)^{-1} (\vec{z}_k - \vec{\mu}^\mathrm{K}_z),
  \qquad
  \hat{\vec{u}}_k = (\matr{\Sigma}^\mathrm{K}_u)^{-1} (\vec{u}^\mathrm{a}_k - \vec{\mu}^\mathrm{K}_u),
  \label{eq:normalization}
\end{equation}
where $\vec{\mu}^\mathrm{K}_z$ and $\vec{\mu}^\mathrm{K}_u$ hold the means and the diagonal matrices $\matr{\Sigma}^\mathrm{K}_z$ and $\matr{\Sigma}^\mathrm{K}_u$ the standard deviations.
In these normalized coordinates, the model reads
\begin{equation}
  \hat{\vec{z}}_{k+1} = \matr{A} \hat{\vec{z}}_k + \matr{B} \hat{\vec{u}}_k .
  \label{eq:koopman-model}
\end{equation}
We identify $\matr{A}$ and $\matr{B}$ from $N_\mathrm{d}$ dynamic transitions $(\hat{\vec{z}}_k, \hat{\vec{u}}_k, \hat{\vec{z}}_{k+1})$, $k \in \mathcal{K}$, that we recorded under time-varying pressures (\sectionref{sec:datasets}).
They solve the ridge regression
\begin{equation}
  [\matr{A} \;\, \matr{B}] = \arg\min_{\matr{A},\, \matr{B}} \; \sum_{k \in \mathcal{K}} \bigl\lVert \hat{\vec{z}}_{k+1} - \matr{A} \hat{\vec{z}}_k - \matr{B} \hat{\vec{u}}_k \bigr\rVert_2^2 + \lambda \bigl\lVert [\matr{A} \;\, \matr{B}] \bigr\rVert_\mathrm{F}^2
  \label{eq:ridge}
\end{equation}
with the weight $\lambda > 0$, which has a closed-form solution not detailed here.

The static inverse model $\vec{g} : \mathbb{R}^2 \to \mathbb{R}^3$ maps a reference position to a pressure that holds the robot there.
We identify it from $N_\mathrm{s}$ pairs of constant pressure $\vec{u}^{(j)}$ and position $\vec{x}^{(j)}$ at which the robot came to rest (\sectionref{sec:datasets}).
The model is linear in its weights $\matr{W}$ and nonlinear in the reference:
\begin{equation}
  \vec{g}(\vec{r}) = \vec{\mu}_u + \matr{\Sigma}_u \matr{W} \vec{\psi}\bigl(\matr{\Sigma}_x^{-1}(\vec{r} - \vec{\mu}_x)\bigr),
  \quad
  \vec{\psi}(\vec{s}) = \bigl[\vec{s}^\top, e^{-\lVert \vec{s} - \vec{c}_1 \rVert^2 / 2\sigma^2}, \dots, e^{-\lVert \vec{s} - \vec{c}_{n_c} \rVert^2 / 2\sigma^2}\bigr]^\top .
  \label{eq:static-inverse}
\end{equation}
Here, $\vec{\mu}_x$ and $\vec{\mu}_u$ hold the means of the positions $\vec{x}^{(j)}$ and of the pressures $\vec{u}^{(j)}$, and the diagonal matrices $\matr{\Sigma}_x$ and $\matr{\Sigma}_u$ hold their standard deviations.
With them, we normalize the data to ${\hat{\vec{x}}^{(j)} = \matr{\Sigma}_x^{-1}(\vec{x}^{(j)} - \vec{\mu}_x)}$ and $\hat{\vec{u}}^{(j)} = \matr{\Sigma}_u^{-1}(\vec{u}^{(j)} - \vec{\mu}_u)$.
The features $\vec{\psi}$ are the normalized position and $n_c$ radial basis functions.
Their centers $\vec{c}_i$ come from k-means on the $\hat{\vec{x}}^{(j)}$, and their width $\sigma$ is half the mean pairwise distance of the centers.
The weights solve a second ridge regression, from the features of the positions to the pressures:
\begin{equation}
  \matr{W} = \arg\min_{\matr{W}} \; \sum_{j=1}^{N_\mathrm{s}} \bigl\lVert \hat{\vec{u}}^{(j)} - \matr{W} \vec{\psi}(\hat{\vec{x}}^{(j)}) \bigr\rVert_2^2 + \lambda_\mathrm{s} \lVert \matr{W} \rVert_\mathrm{F}^2 .
  \label{eq:static-fit}
\end{equation}
Three pressures map to two position coordinates, so many pressures reach one position, and $\vec{g}$ returns approximately their average in the data.

For rLQR, we fit linear counterparts of both models to the same data, without lifting, past pressures, normalization or regularization.
The dynamic model acts on the current position and its $d$ delayed values:
\begin{equation}
  \vec{\zeta}_{k+1} = \matr{A}_\mathrm{r} \vec{\zeta}_k + \matr{B}_\mathrm{r} \vec{u}^\mathrm{a}_k,
  \qquad
  \vec{\zeta}_k = [\vec{x}_k^\top, \vec{x}_{k-1}^\top, \dots, \vec{x}_{k-d}^\top]^\top \in \mathbb{R}^{2(d+1)} .
  \label{eq:delay-model}
\end{equation}
It has the same number of delays as $\vec{z}_k$, so both states span the same history.
The static model is the affine map
\begin{equation}
  \vec{g}_\mathrm{r}(\vec{r}) = \matr{G} \vec{r} + \vec{g}_0 .
  \label{eq:affine-inverse}
\end{equation}
We fit $[\matr{A}_\mathrm{r} \;\, \matr{B}_\mathrm{r}]$ by \eqref{eq:ridge} and $[\matr{G} \;\, \vec{g}_0]$ by \eqref{eq:static-fit}, both with a weight of zero and on data in metres and bar.
In these fits, $\vec{\zeta}_k$ takes the place of $\hat{\vec{z}}_k$, and the affine features $[\vec{x}^\top, 1]^\top$ take the place of $\vec{\psi}$.
The offset $\vec{g}_0$ is needed because the origin of $\vec{x}$ is the rest position at \qty{0}{bar}, while the held pressures average about \qty{1}{bar} per muscle.

\subsection{Controllers}
\label{sec:controllers}

We build four controllers on these models: LQR with the nonlinear feedforward $\vec{g}$ (nLQR); Koopman MPC (kMPC); reference LQR with linear counterparts (rLQR); and feedforward alone (FF).

\paragraph{nLQR:} 
This controller adds LQR feedback on the state \eqref{eq:delay-state} to the nonlinear feedforward:
\begin{equation}
  \vec{u}_k = \vec{g}(\vec{r}_k) - \matr{\Sigma}^\mathrm{K}_u \matr{K} (\matr{\Sigma}^\mathrm{K}_z)^{-1} (\vec{z}_k - \vec{z}^\mathrm{ref}_k) .
  \label{eq:nlqr}
\end{equation}
It uses $\vec{g}$ of \eqref{eq:static-inverse} and the Koopman model of \eqref{eq:koopman-model}.
$\matr{K}$ is the discrete LQR gain for $(\matr{A}, \matr{B})$ with the weights $\matr{Q}$ and $\matr{R}$, and $\matr{\Sigma}^\mathrm{K}_u$ and $\matr{\Sigma}^\mathrm{K}_z$ of \eqref{eq:normalization} convert it to physical units.
The reference state $\vec{z}^\mathrm{ref}_k$ has the form of \eqref{eq:delay-state}, with $\vec{r}$ in place of $\vec{x}$ and $\vec{g}(\vec{r})$ in place of $\vec{u}^\mathrm{a}$.
$\matr{Q}$ weighs the current position entries of $\vec{z}_k$ with $q_\mathrm{pos}$ and all other entries with $q_\mathrm{lift}$, and $\matr{R} = \mathrm{diag}(r_1, r_2, r_3)$.
The feedforward depends only on the reference, so it does not change $\matr{K}$, and the controller needs no online optimization.

We tune the input weights of this controller on the robot.
The state weight $\matr{Q}$ stays fixed, as the gains depend only on the ratio of the state weight to the input weight.
We search for the diagonal of its input weight $\matr{R} = \mathrm{diag}(r_1, r_2, r_3)$ that solves
\begin{equation}
  \min_{r_1, r_2, r_3 > 0} \; \frac{1}{\lvert \mathcal{T} \rvert} \sum_{\tau \in \mathcal{T}} \bigl( \mathrm{RMSE}_\tau + w_{\Delta u}\,\mathrm{RMS}_\tau(\Delta \vec{u}) \bigr),
  \label{eq:tuning-cost}
\end{equation}
where $\mathcal{T}$ is the set of tuning trajectories.
Both terms are measured in a run of the controller on the trajectory $\tau$ with the gain that follows from $\matr{R}$, and they penalize tracking error and input chatter.
Each evaluation of this cost needs one run per tuning trajectory and gives no gradient, so we solve the problem with Bayesian optimization.
We reject some gains without a run on the robot: while $\Pi$ is inactive, the pressure entries of $\vec{z}_k - \vec{z}^\mathrm{ref}_k$ are the past feedback terms of \eqref{eq:nlqr}, so the feedback term $\vec{u}^\mathrm{fb}_k = \vec{u}_k - \vec{g}(\vec{r}_k)$ follows the recursion $\vec{u}^\mathrm{fb}_k = \sum_{j=1}^{d} \matr{M}_j \vec{u}^\mathrm{fb}_{k-j} + \dots$, where $\matr{M}_j$ is the block of $-\matr{\Sigma}^\mathrm{K}_u \matr{K} (\matr{\Sigma}^\mathrm{K}_z)^{-1}$ that multiplies $\vec{u}^\mathrm{a}_{k-j}$.
We reject a gain if this recursion alone is unstable \mbox{(spectral radius $\geq 1$)}.

\paragraph{kMPC:} 
This Koopman MPC is our first reference and replaces the fixed gain of nLQR with a quadratic program (QP), which it solves at every step.
It uses the same two models as nLQR: the Koopman model \eqref{eq:koopman-model} predicts the lifted positions, and $\vec{g}$ of \eqref{eq:static-inverse} gives the input reference.
Of \eqref{eq:koopman-model}, kMPC needs only the rows that predict the newest lifted block $\vec{\phi}_{k+1} = \vec{\phi}(\vec{x}_{k+1})$, converted to physical units:
\begin{equation}
  \vec{\phi}_{k+1} = \matr{A}_\phi \tilde{\vec{\phi}}_k + \matr{B}_\phi \tilde{\vec{u}}_k,
  \qquad
  \tilde{\vec{\phi}}_k = [\vec{\phi}_{k-d}^\top, \dots, \vec{\phi}_k^\top]^\top,
  \quad
  \tilde{\vec{u}}_k = [\vec{u}_{k-d}^\top, \dots, \vec{u}_k^\top]^\top,
  \label{eq:mpc-model}
\end{equation}
with $\matr{A}_\phi \in \mathbb{R}^{p \times p(d+1)}$ and $\matr{B}_\phi \in \mathbb{R}^{p \times m(d+1)}$.
At every step $k$, kMPC solves the following problem over the horizon $N$, in which the index $i$ counts from $k$:
\begin{equation}
  \begin{alignedat}{2}
    \min_{\vec{u}_0, \dots, \vec{u}_{N-1}} \quad
      & \sum_{i=1}^{N-1} \lVert \vec{\phi}(\vec{r}_{k+i}) - \vec{\phi}_i \rVert_{\matr{Q}_\phi}^2
        + \lVert \vec{\phi}(\vec{r}_{k+N}) - \vec{\phi}_N \rVert_{\matr{T}_\phi}^2 \span\span \\
      & + \sum_{i=0}^{N-1} \lVert \vec{u}_i - \vec{g}(\vec{r}_{k+i+1}) \rVert_{\matr{R}_u}^2 \span\span \\
    \text{s.t.} \quad
      & \vec{\phi}_{i+1} = \matr{A}_\phi \tilde{\vec{\phi}}_i + \matr{B}_\phi \tilde{\vec{u}}_i, & \qquad & i = 0, \dots, N-1,\\
      & \vec{\phi}_{-j} = \vec{\phi}(\vec{x}_{k-j}), & & j = 0, \dots, d,\\
      & \vec{u}_{-j} = \vec{u}^\mathrm{a}_{k-j}, & & j = 1, \dots, d,\\
      & \vec{0} \le \vec{u}_i \le \bar{p}\vec{1}, \quad
        \vec{1}^\top \vec{u}_i \le 2\bar{p} - \varepsilon, & & i = 0, \dots, N-1,\\
      & \lvert \vec{u}_i - \vec{u}_{i-1} \rvert \le \Delta u_\mathrm{max}\vec{1}, & & i = 0, \dots, N-1.
  \end{alignedat}
  \label{eq:mpc-problem}
\end{equation}
The cost penalizes the lifted tracking error with the weights $\matr{Q}_\phi$ and $\matr{T}_\phi$ (terminal), and the deviation from the input reference with $\matr{R}_u$.
The input reference is $\vec{g}(\vec{r}_{k+i+1})$, since $\vec{u}_i$ first affects $\vec{\phi}_{i+1}$.
The model is linear and the cost quadratic, so \eqref{eq:mpc-problem} is a QP in the inputs (\appendixref{sec:mpc-appendix}).
kMPC commands the first input of its solution, $\vec{u}_k = \vec{u}_0$.
kMPC is not tuned: its weights are those of nLQR in physical units (\sectionref{sec:settings}).

\paragraph{rLQR:} 
Based on the work of \citet{haggerty2023control}, this controller serves as our second reference. It has the structure of nLQR, yet is built on the linear counterparts:
\begin{equation}
  \vec{u}_k = \vec{g}_\mathrm{r}(\vec{r}_k) - \matr{K}_\mathrm{r} (\vec{\zeta}_k - \vec{\zeta}^\mathrm{ref}_k) .
  \label{eq:rlqr}
\end{equation}
It uses $\vec{g}_\mathrm{r}$ of \eqref{eq:affine-inverse} and the model \eqref{eq:delay-model}.
$\matr{K}_\mathrm{r}$ is the discrete LQR gain for $(\matr{A}_\mathrm{r}, \matr{B}_\mathrm{r})$ with the weights $\matr{Q}_\mathrm{r} = \matr{I}$ and a diagonal $\matr{R}_\mathrm{r}$.
The reference state $\vec{\zeta}^\mathrm{ref}_k$ stacks the references $\vec{r}_k, \dots, \vec{r}_{k-d}$ as $\vec{\zeta}_k$ stacks the positions.
The model is in physical units, so \eqref{eq:rlqr} needs no scaling.
Tuning is done almost exactly as for nLQR: via Bayesian optimization of the cost \eqref{eq:tuning-cost}, keeping $\matr{Q}_\mathrm{r}$ constant and adjusting $\matr{R}_\mathrm{r}$ over a set of tuning trajectories $\tau\in\mathcal{T}$;
the only difference is the lack of a spectral radius rejection test, as the state $\vec{\zeta}_k$ holds no pressures $\vec{u}$ and is therefore not capable of recursion.

\paragraph{FF:} 
Lastly, this controller commands the output of the static inverse model \eqref{eq:static-inverse} alone:
\begin{equation}
  \vec{u}_k = \vec{g}(\vec{r}_k).
  \label{eq:ff}
\end{equation}
It uses no dynamic model and no measurement, so it shows what $\vec{g}$ achieves without feedback.

\section{Experiments}
\label{sec:experiments}

\subsection{Datasets}
\label{sec:datasets}

We collected two datasets on the robot in one session, with all commanded pressures in the admissible set $\mathcal{U}$.
\appendixref{sec:experiments-appendix} describes their collection in more detail and shows both datasets (\figureref{fig:training-data}).

To learn the \textbf{static inverse model} and the affine map of rLQR, we applied \num{2167} step inputs and recorded the position at the end of each \qty{1.3}{\second} hold.
The inputs were \num{1800} random pressures, \num{120} random pressures for each muscle alone with the other two at \qty{0}{bar}, and the 7 corners of the box that lie in $\mathcal{U}$.
We applied the steps consecutively without returning to \qty{0}{bar}, so each reading includes any hysteresis from the preceding step.
The measured positions enclose all 14 reference trajectories.

To learn the \textbf{dynamical models} for nLQR and rLQR, we applied \num{18100} pressure samples at \qty{30}{\hertz}, about \qty{10}{\minute} in total, in segments of ramps and chirps.
We split the samples of each input family into training (\qty{80}{\percent}) and validation.
This gave \num{1733} training and 434 validation samples in the static dataset, and \num{14480} training and \num{3620} validation samples in the dynamic dataset.

\subsection{Identification and Controller Settings}
\label{sec:settings}

We tested a set of 16 different lifting functions, and chose the one with the least prediction error.
It had $p = 16$ functions of the position: its two coordinates, seven monomials up to fourth order, six trigonometric functions and a constant.
We set the delay to $d = 6$, after which the one-step prediction error on the dynamic validation data stopped decreasing noticeably.
This gave a state $\vec{z}_k$ with 130 entries.
The static inverse model used $n_c = 100$ centers.

The LQR of nLQR weighted the current position entries of the normalized state with $q_\mathrm{pos} = 1$ and all other entries with $q_\mathrm{lift} = 10^{-8}$.
The tuning (\sectionref{sec:controllers}) evaluated 150 candidate input weights for nLQR and for rLQR.
kMPC used a horizon of $N = 10$ samples (\qty{0.33}{\second}) and a step limit of $\Delta u_\mathrm{max} = \qty{0.2}{bar}$.
Its weights $\matr{Q}_\phi = \matr{T}_\phi$ and $\matr{R}_u$ were the nLQR weights converted to physical units, without further tuning.
\appendixref{sec:experiments-appendix} lists the lifting functions and the remaining settings.

\subsection{Reference Trajectories and Test Protocol}
\label{sec:trajectories}

We tested the controllers on 14 planar trajectories at two speeds.
The base trajectories ($1\times$ speed) contain 900 samples each, which take \qty{30}{\second} at \qty{30}{\hertz} with average path speeds of \qtyrange{6.6}{10}{\milli\metre\per\second}.
The fast trajectories ($3\times$ speed) follow the same paths in 300 samples, or \qty{10}{\second}.
The circle, the spirals and the figure-eights move smoothly, while the square, the hexagon and the stars change direction abruptly at their corners and spikes.
All trajectories were scaled to fit the reachable space of the end-effector, and the hexagon follows a simplified border of this space.
The horizontal spiral and the 6-spike star started from its top spike formed the tuning set, and the other 12 trajectories were held out (i.e., not used for tuning).

Before each run, we vented the robot and waited until its position stayed constant within \qty{0.1}{\milli\metre} for \qty{1}{\second}.
All trajectories began with a \qty{3}{\second} approach to the starting position and a \qty{1}{\second} hold there, which are not included in the analysis below.
Each controller ran each trajectory five times at each speed in rotating order to spread out slow drift.
A safety layer in the control stack automatically vented the robot and voided the run if the position or the input left its safe range (\appendixref{sec:experiments-appendix}).

For each run, we computed the RMSE over all samples and both position axes, which is $1/\sqrt{2}$ of the Euclidean RMS error, and the maximum of the Euclidean error $\lVert \vec{x}_k - \vec{r}_k \rVert_2$.
We also computed the RMS of the second difference of position as smoothness, the RMS of $\Delta \vec{u}$ per step, the share of steps in which $\Pi$ was active, and the per-step controller time.
As the lag of a run, we took the time shift of the reference that minimized its RMSE.
We compared the controllers per trajectory, using the median and spread over the valid repeats.
For the mean RMSE and the mean maximum error over the held-out trajectories, we took the median over all five repeats and punished each voided run with \qty{20}{\milli\metre}.
This is approximately three times the largest RMSE of any valid run.

\section{Results}
\label{sec:results}

\paragraph{Base speed:}
At the base speed, nLQR tracked slightly more accurately than kMPC, at about a tenth of the computation (\figureref{fig:tracking-examples} and \tableref{tab:metrics}).
Their mean RMSE over the 12 held-out trajectories was \qty{1.11}{\milli\metre} and \qty{1.20}{\milli\metre}.
nLQR was lower on 10 of them, and the two differed by at most \qty{0.19}{\milli\metre}.
nLQR did not track the two tuning trajectories better than the held-out ones (\qty{1.16}{\milli\metre} horizontal spiral, \qty{1.17}{\milli\metre} 6-spike star).

\paragraph{$3\times$ speed:}
At $3\times$ speed, the errors of nLQR and kMPC rose, and the two tracked about equally well on average.
nLQR remained more accurate on the smooth shapes, at \qty{1.68}{\milli\metre} against \qty{1.88}{\milli\metre}.
It was also more accurate on the square and the hexagon, at \qty{1.55}{\milli\metre} against \qty{1.65}{\milli\metre}.
kMPC was more accurate on the stars, at \qty{1.61}{\milli\metre} against \qty{1.77}{\milli\metre}.
nLQR trailed the reference by \qty{50}{\milli\second} at the base speed and by \qty{38}{\milli\second} at $3\times$ speed, whereas kMPC trailed it by \qty{14}{\milli\second} at the base speed and led it by \qty{3}{\milli\second} at $3\times$ speed.
The time per step of either controller rose by less than \qty{0.1}{\milli\second} with speed.
Measured smoothness contained encoder jitter: nLQR already read \qty{64}{\milli\metre\per\second\squared} at standstill.

\begin{figure}[p]
  \floatconts
    {fig:tracking-examples}
    {\caption{Tracking results of all four controllers: nLQR (blue, continuous, circles), kMPC (green, dotted, diamonds), rLQR (orange, dashed, squares), and FF (black, dash-dotted, triangles).
    A) and B)~Measured end-effector paths on the hexagon, the 6-spike star and the figure-eight at the base speed of \qty{30}{\second} per shape in A) and \qty{10}{\second} per shape in B), over the reference (wide gray line), whose start is marked by a dot.
    The panels
    show the run with the median RMSE of the valid repeats.
    C) and D)~Position RMSE on all 14 reference trajectories, whose paths head the columns, at the base speed in C) and at $3\times$ speed in D), as the median of the valid ones of five repeats; gray columns mark the tuning trajectories of the LQR gains.
    At $3\times$ speed, the safety layer voided all runs of rLQR on six trajectories, marked by crosses.}}
    {\input{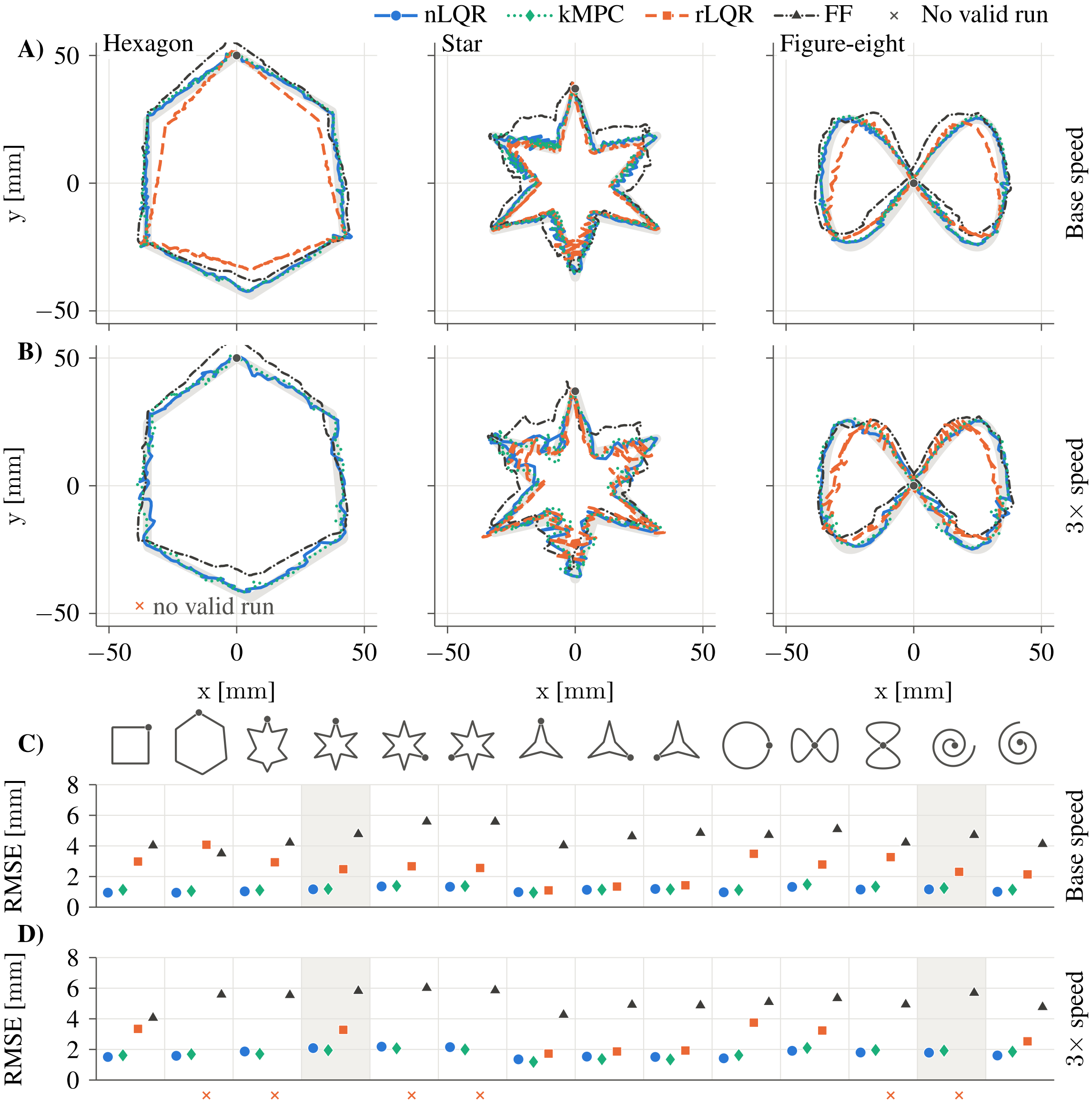}\par\vspace{-3mm}}
  \vspace{-5mm}
\end{figure}

\providecommand{\metricsrow}[8]{#2 & #3 & #4 & #5 & #6 & #7 & #8 \\}
\providecommand{\metricspartial}[1]{#1${}^*$}
\providecommand{\metricspartialtrajectoriesat}[1]{\csname metricspartialtrajectories x#1\endcsname}
\providecommand{\metricsrowsat}[1]{\csname metricsrows x#1\endcsname}
\providecommand{\metricstrajectoriesat}[1]{\csname metricstrajectories x#1\endcsname}
\expandafter\newcommand\csname metricstrajectories x1\endcsname{12}
\expandafter\newcommand\csname metricsrows x1\endcsname{%
  \metricsrow{C1}{nLQR}{1.11}{3.7}{434}{0.028}{0.4}{0.18 / 0.58}
  \metricsrow{C3ff}{kMPC}{1.20}{4.0}{423}{0.027}{0.0}{1.76 / 4.64}
  \metricsrow{HK6affrob}{rLQR}{2.56}{7.7}{502}{0.068}{4.7}{0.09 / 0.29}
  \metricsrow{FF}{FF}{4.55}{14.4}{132}{0.014}{0.3}{0.11 / 0.34}
}
\expandafter\newcommand\csname metricstrajectories x3\endcsname{12}
\expandafter\newcommand\csname metricspartialtrajectories x3\endcsname{7}
\expandafter\newcommand\csname metricsrows x3\endcsname{%
  \metricsrow{C1}{nLQR}{1.70}{5.7}{1079}{0.069}{0.5}{0.21 / 0.59}
  \metricsrow{C3ff}{kMPC}{1.71}{5.8}{1069}{0.065}{0.0}{1.85 / 4.56}
  \metricsrow{HK6affrob}{rLQR}{11.32}{13.7}{\metricspartial{1749}}{\metricspartial{0.176}}{\metricspartial{2.1}}{\metricspartial{0.09 / 0.29}}
  \metricsrow{FF}{FF}{5.10}{15.8}{380}{0.041}{0.2}{0.11 / 0.34}
}
\newcommand{\metricstrajectories}{12}
\newcommand{\metricsrows}{\metricsrowsat{1}}

\begin{table}[t]
  \floatconts
    {tab:metrics}
    {\caption{Mean over the \metricstrajectories{} held-out trajectories at the base speed and at $3\times$ speed.
    The RMSE counts each voided run as \qty{20}{\milli\metre}, and the other columns use the valid runs only.
    ${}^*$Marked values cover only the \metricspartialtrajectoriesat{3} held-out trajectories on which rLQR kept a valid run.}}
    {\small\setlength{\tabcolsep}{4pt}%
    \renewcommand{\metricsrow}[8]{& #2 & #3 & #4 & #5 & #6 & #7 & #8 \\}%
    \newcommand{\speedlabel}[1]{\smash{\rotatebox[origin=c]{90}{\footnotesize #1}}}%
    \begin{tabular}{@{}c@{\hspace{3pt}}lcccccc}
      \hline
      & Controller & RMSE & Max.\ error & Smoothness & RMS $\Delta \vec{u}$ & $\Pi$ active & Time per step \\
      & & [\unit{\milli\metre}] & [\unit{\milli\metre}] & [\unit{\milli\metre\per\second\squared}] & [\unit{bar}] & [\unit{\percent}] & median / p99 [\unit{\milli\second}] \\
      \hline
      \multirow{4}{*}{\speedlabel{Base speed}}
      \metricsrowsat{1}
      \hline
      \multirow{4}{*}{\speedlabel{$3\times$ speed}}
      \metricsrowsat{3}
      \hline
    \end{tabular}}
\end{table}

\paragraph{rLQR:}
This controller was the least accurate of the three feedback controllers, and at $3\times$ speed the safety layer voided many of its runs.
At the base speed, it kept all 70 runs, and its mean RMSE over the 12 held-out trajectories was \qty{2.56}{\milli\metre}.
At $3\times$ speed, the safety layer voided 41 runs: 35 for input chatter and 6 for a position jump.
It left no valid runs on 6 trajectories (\figureref{fig:tracking-examples}).
With each voided run counted as \qty{20}{\milli\metre}, its mean RMSE over the held-out trajectories was \qty{11.32}{\milli\metre}, against $\approx$\qty{1.7}{\milli\metre} for nLQR and kMPC.
In its tuning on the robot, the safety layer had already voided 62 of the 150 evaluations.

\paragraph{FF:}
This controller tracked far less accurately than nLQR.
At the base speed ($3\times$ speed), its RMSE was 3.7 to 4.8 (2.7 to 3.6) times that of nLQR on every trajectory, with a mean of \qty{4.55}{\milli\metre} (\qty{5.10}{\milli\metre}) over the 12 held-out trajectories.

\section{Discussion and Conclusion}
\label{sec:discussion}

On our robot, a fixed LQR gain with a learned nonlinear feedforward without online optimization tracked slightly more accurately than Koopman MPC.
Both controllers take their steady-state pressures from $\vec{g}$: nLQR applies it directly, and kMPC uses it in its input reference.
The comparison therefore tests a fixed gain against a constrained optimization over a horizon on the same static map, and it does not test the static map itself.
The static map alone was not enough, since FF had 3.7 to 4.8 times the RMSE of nLQR on every trajectory, so most of the accuracy came from the feedback.
nLQR tracked the held-out trajectories as well as the tuning trajectories, which gives no sign that its tuning favored its own two trajectories.
At our \qty{30}{\hertz} rate, the computational saving has no effect on tracking, because even the 99th percentile of kMPC stayed far below the sample period.

At $3\times$ speed, nLQR and kMPC tracked about equally well on average, and the advantage of kMPC on the stars came from a lag.
nLQR applies $\vec{g}(\vec{r}_k)$ and its feedback corrects an error only once it appears, so it trailed the reference by \qty{38}{\milli\second} to \qty{50}{\milli\second}, whereas kMPC predicts ten samples ahead and pulls its inputs toward $\vec{g}(\vec{r}_{k+i+1})$, which acts as a preview.
A lag should cost most where the reference changes direction abruptly, which is consistent with the advantage of kMPC on the stars.
With the reference shifted by its lag, nLQR reached \qty{1.61}{\milli\metre} on these stars, against \qty{1.77}{\milli\metre} unshifted and \qty{1.61}{\milli\metre} for kMPC, so the lag accounts for the whole gap.

The lower accuracy of rLQR describes our implementation on this robot and does not isolate a single cause.
rLQR differs from nLQR in its model, which holds delayed positions without lifting functions or past pressures, and in its affine feedforward.
\citet{haggerty2023control} found a linear map sufficient on fabric muscles with a hysteresis of about \qty{1}{\percent}, and they reported no gain in pointing accuracy from monomial observables.
Our McKibben muscles in a foam casing add hysteresis \citep{bruder2021data}, but our data do not separate the effect of the map from that of the model.
The tuning of rLQR also points to a narrow range of safe gains: the safety layer voided 62 of its 150 tuning evaluations, which is consistent with the 41 of its 70 runs that it voided at $3\times$ speed.

Three findings may guide the control of other pneumatic soft robots.
First, accurate tracking did not need online optimization: once a learned static inverse model supplied the steady-state pressures, a fixed gain tracked as accurately as Koopman MPC, at about a tenth of its online computation.
Second, the two learned models had separate roles, since the feedforward supplied the steady-state pressures and the feedback most of the accuracy.
Third, what the optimization added was its preview, which paid off only where the reference changed direction abruptly at $3\times$ speed.
Learning kept the effort low: both models came from the data of one session, and Bayesian optimization on the robot chose the weights on a lifted state with 130 entries, which have no physical meaning.
These findings come from one robot, a planar task and references with average path speeds up to \qty{30}{\milli\metre\per\second}.
kMPC used the weights of nLQR converted to physical units without its own tuning, so a separately tuned kMPC might track more accurately.
Moreover, $\vec{g}$ returns one pressure per position, so it does not model hysteresis, which the feedback has to correct.

A preview in the feedforward of nLQR, such as $\vec{g}(\vec{r}_{k+1})$, could remove part of its lag at the same online cost, which we did not test.
Beyond this robot, faster references, a spatial task and other soft robots would show how far a fixed gain carries.
Its lower computation would matter most on smaller, embedded processors.

\bibliography{references}

\appendix
\section{Implementation of kMPC}
\label{sec:mpc-appendix}

\paragraph{Model.}
kMPC needs only the lifting $\vec{\phi}$, the delay $d$ and the matrices $\matr{A}_\phi$ and $\matr{B}_\phi$ of \eqref{eq:mpc-model}.
These are the rows of the identified model $(\matr{A}, \matr{B})$ of \sectionref{sec:models} that predict the newest lifted block, converted to physical units with the normalization means and scalings.
The constant entry of $\vec{\phi}$ absorbs the offset that this conversion creates.
The fitted delay-shift rows of $\matr{A}$ are not used, since the shift of the history is exact.

\paragraph{Prediction matrices.}
The decision variable $\bar{\vec{u}}$ stacks the $d$ past inputs $\vec{u}_{-d}, \dots, \vec{u}_{-1}$ and the inputs $\vec{u}_0, \dots, \vec{u}_{N-1}$ of \eqref{eq:mpc-problem}.
The lifted history evolves as $\tilde{\vec{\phi}}_{i+1} = \tilde{\matr{A}} \tilde{\vec{\phi}}_i + \tilde{\matr{B}} \tilde{\vec{u}}_i$ with
\begin{equation*}
  \tilde{\matr{A}} = \begin{bmatrix} \matr{0}_{pd \times p} & \matr{I}_{pd} \\ \multicolumn{2}{c}{\matr{A}_\phi} \end{bmatrix} \in \mathbb{R}^{p(d+1) \times p(d+1)},
  \qquad
  \tilde{\matr{B}} = \begin{bmatrix} \matr{0}_{pd \times m(d+1)} \\ \matr{B}_\phi \end{bmatrix}.
\end{equation*}
The selection matrices
\begin{gather*}
  \matr{E} = \begin{bmatrix} \matr{0}_{p \times pd} & \matr{I}_p \end{bmatrix},
  \qquad
  \matr{P}_i = \begin{bmatrix} \matr{0}_{m \times m(d+i)} & \matr{I}_m & \matr{0}_{m \times m(N-1-i)} \end{bmatrix},
  \\
  \matr{S}_j = \begin{bmatrix} \matr{0}_{m(d+1) \times mj} & \matr{I}_{m(d+1)} & \matr{0}_{m(d+1) \times m(N-1-j)} \end{bmatrix}
\end{gather*}
extract the newest lifted block $\vec{\phi}_i = \matr{E} \tilde{\vec{\phi}}_i$ from the history, and $\tilde{\vec{u}}_j = \matr{S}_j \bar{\vec{u}}$ and $\vec{u}_i = \matr{P}_i \bar{\vec{u}}$ from the decision variable.
Inserting $\tilde{\vec{\phi}}_1 = \tilde{\matr{A}} \tilde{\vec{\phi}}_0 + \tilde{\matr{B}} \matr{S}_0 \bar{\vec{u}}$ into the next step and repeating gives
\begin{equation*}
  \tilde{\vec{\phi}}_i = \tilde{\matr{A}}^{i} \tilde{\vec{\phi}}_0 + \bar{\matr{M}}_i \bar{\vec{u}},
  \qquad
  \bar{\matr{M}}_1 = \tilde{\matr{B}} \matr{S}_0,
  \qquad
  \bar{\matr{M}}_{i+1} = \tilde{\matr{A}} \bar{\matr{M}}_i + \tilde{\matr{B}} \matr{S}_i,
\end{equation*}
so that
\begin{equation}
  \vec{\phi}_i = \matr{E} \tilde{\matr{A}}^{i} \tilde{\vec{\phi}}_0 + \matr{E} \bar{\matr{M}}_i \bar{\vec{u}},
  \qquad
  \bar{\matr{M}}_i = \sum_{j=0}^{i-1} \tilde{\matr{A}}^{\,i-1-j} \tilde{\matr{B}} \matr{S}_j,
  \qquad i = 1, \dots, N,
  \label{eq:mpc-prediction}
\end{equation}
with $\bar{\matr{M}}_i \in \mathbb{R}^{p(d+1) \times m(N+d)}$.
Only the products $\matr{E} \bar{\matr{M}}_i$ and $\matr{E} \tilde{\matr{A}}^{i}$, $i = 1, \dots, N$, are stored.
The measured history $\tilde{\vec{\phi}}_0$ is not part of the decision variable; it enters only the linear cost term, so the QP size does not depend on $p$.

\paragraph{Quadratic program.}
Substituting \eqref{eq:mpc-prediction} into the cost of \eqref{eq:mpc-problem} gives the quadratic program
\begin{equation}
  \min_{\bar{\vec{u}}} \; \tfrac{1}{2} \bar{\vec{u}}^\top \matr{H} \bar{\vec{u}} + \vec{f}_k^\top \bar{\vec{u}}
  \quad \text{subject to the input constraints of \eqref{eq:mpc-problem}},
  \label{eq:mpc-qp}
\end{equation}
with $\matr{H} \in \mathbb{R}^{m(N+d) \times m(N+d)}$ and $\vec{f}_k \in \mathbb{R}^{m(N+d)}$.
To minimize the computational overhead, most QP data are computed once and stay constant throughout the run.
These are the Hessian $\matr{H}$, the matrix $[\matr{I}_{md} \;\, \matr{0}_{md \times mN}]$ of the history equality, the rate-limit matrix $[\matr{D}^\top, -\matr{D}^\top]^\top \in \mathbb{R}^{2mN \times m(N+d)}$ with the block difference matrix $\matr{D}$, the $N$ plane rows and the input bounds.
At each step, two parts of the QP change.
The linear term $\vec{f}_k$ is recomputed from the measured history $\tilde{\vec{\phi}}_0$, the lifted references $\vec{\phi}(\vec{r}_{k+1}), \dots, \vec{\phi}(\vec{r}_{k+N})$ and the input references $\vec{u}^\mathrm{ref}_i$, on which it depends affinely.
The right-hand side of the history equality is set to the last $d$ applied pressures.

\paragraph{Cost matrices.}
With $\matr{Q}_{\phi,i} = \matr{Q}_\phi$ for $i < N$ and $\matr{Q}_{\phi,N} = \matr{T}_\phi$, each state term of \eqref{eq:mpc-problem} expands, up to a constant, to
\begin{equation*}
  \lVert \vec{\phi}(\vec{r}_{k+i}) - \vec{\phi}_i \rVert_{\matr{Q}_{\phi,i}}^2
  = \bar{\vec{u}}^\top \underbrace{\bar{\matr{M}}_i^\top \matr{E}^\top \matr{Q}_{\phi,i} \matr{E} \bar{\matr{M}}_i}_{\bar{\matr{Q}}_i} \bar{\vec{u}}
  + \underbrace{2 \bigl( \matr{E} \tilde{\matr{A}}^{i} \tilde{\vec{\phi}}_0 - \vec{\phi}(\vec{r}_{k+i}) \bigr)^{\!\top} \matr{Q}_{\phi,i} \matr{E} \bar{\matr{M}}_i}_{\bar{\vec{f}}_{i,k}^\top} \bar{\vec{u}}
  + \text{const},
\end{equation*}
and each input term to $\bar{\vec{u}}^\top \matr{P}_i^\top \matr{R}_u \matr{P}_i \bar{\vec{u}} - 2 (\vec{u}^\mathrm{ref}_i)^\top \matr{R}_u \matr{P}_i \bar{\vec{u}} + \text{const}$.
Because of the factor $\tfrac{1}{2}$ in the objective of \eqref{eq:mpc-qp},
\begin{equation*}
  \matr{H} = 2 \sum_{i=1}^{N} \bar{\matr{Q}}_i + 2 \sum_{i=0}^{N-1} \matr{P}_i^\top \matr{R}_u \matr{P}_i,
  \qquad
  \vec{f}_k = \sum_{i=1}^{N} \bar{\vec{f}}_{i,k} - 2 \sum_{i=0}^{N-1} \matr{P}_i^\top \matr{R}_u \vec{u}^\mathrm{ref}_i .
\end{equation*}
$\matr{H}$ is formed once and symmetrized numerically.
Online, $\vec{f}_k$ requires the $N$ products $\matr{E} \tilde{\matr{A}}^{i} \tilde{\vec{\phi}}_0$ and their products with the stored $\matr{Q}_{\phi,i} \matr{E} \bar{\matr{M}}_i$; with a constant $\vec{u}^\mathrm{ref}$, the input part of $\vec{f}_k$ is also precomputed.

\paragraph{Constraint matrices.}
The history equality is $[\matr{I}_{md} \;\, \matr{0}_{md \times mN}] \, \bar{\vec{u}} = [(\vec{u}^\mathrm{a}_{k-d})^\top, \dots, (\vec{u}^\mathrm{a}_{k-1})^\top]^\top$.
The rate limit uses the block difference matrix $\matr{D} = [\matr{0}_{mN \times m(d-1)} \;\, \matr{D}_0]$ with $\matr{D}_0 \in \mathbb{R}^{mN \times m(N+1)}$.
$\matr{D}_0$ has $-\matr{I}_m$ on its block diagonal and $\matr{I}_m$ on its first block superdiagonal, and it acts on the blocks $\vec{u}_{-1}, \dots, \vec{u}_{N-1}$.
The product $\matr{D} \bar{\vec{u}}$ therefore stacks the steps $\vec{u}_0 - \vec{u}_{-1}$ to $\vec{u}_{N-1} - \vec{u}_{N-2}$.
Both signs give the $2mN$ rows $[\matr{D}^\top, -\matr{D}^\top]^\top \bar{\vec{u}} \le \Delta u_\mathrm{max} \vec{1}_{2mN}$.
The construction needs $d \ge 1$, which provides the block $\vec{u}_{-1}$.
The plane rows are
\begin{equation*}
  \vec{1}^\top \matr{P}_i \bar{\vec{u}} \le 2\bar{p} - \varepsilon,
  \qquad i = 0, \dots, N-1.
\end{equation*}
They are constant, so they are built once and appended to the rate-limit rows.
The QP is feasible whenever $\vec{u}^\mathrm{a}_{k-1} \in \mathcal{U}$.
If $\vec{1}^\top \vec{u}^\mathrm{a}_{k-1} \le 2\bar{p} - \varepsilon$, holding $\vec{u}^\mathrm{a}_{k-1}$ satisfies all rows.
Otherwise the two largest entries of $\vec{u}^\mathrm{a}_{k-1}$ exceed $(\bar{p} - \varepsilon)/2$, and lowering each by $\varepsilon/2$ gives a feasible $\vec{u}_0$, which is then held over the horizon.
With $\Delta u_\mathrm{max} = \qty{0.2}{bar}$ and $\varepsilon/2 = \qty{0.0005}{bar}$, this step lies well within the step limit.
The bounds are $\vec{0} \le \vec{u}_i \le \bar{p}\vec{1}$ for $i \ge 0$ and unbounded for the history entries, which the equality fixes.
In total the QP has $m(N+d)$ variables, $md$ equality rows, $2mN$ rate-limit rows, $N$ plane rows and $2mN$ finite bounds.

\paragraph{Initialization, references and failures.}
Before each run the robot settles at rest under zero pressure, and the controller is initialized with all $d+1$ blocks of $\tilde{\vec{\phi}}_0$ set to the lifted rest position and the input history set to zero.
One solve in this state also moves the set-up of the QP matrices and the loading of the solver out of the timed control loop.
At every subsequent step the newest measurement and the last applied pressure are shifted into the histories before the solve.
Beyond the end of a trajectory, the reference is held at its last sample.
If the solver does not report success, the controller holds the last applied pressure; the run is stopped and marked invalid after three consecutive failures.

\section{Details of the Experiments}
\label{sec:experiments-appendix}

\paragraph{Data collection.}
Before the first input, we set all pressures to \qty{0}{bar} for \qty{1}{\second} and took the measured position as the origin of the robot frame.
We logged the commanded pressures and the measured positions.
We drew random pressures from maximin Latin hypercube designs over the box $[0, \bar{p}]^3$.
We applied to each random pressure with $\vec{1}^\top \vec{u} > 2\bar{p}$ the input constraint mapping $\Pi$ to keep it in the admissible set.
We chose the hold time of \qty{1.3}{\second} in the static dataset with a margin, as tests had found transients shorter than \qty{0.75}{\second}.
In the dynamic dataset, we applied the segments directly one after another, so the pressure jumped between segments.
Both static and dynamic data collection are shown in \figureref{fig:training-data}.

\begin{figure}[t]
  \floatconts
    {fig:training-data}
    {\caption{Training data.
    A)~Measured end-effector positions for all static step inputs: random pressures on all three muscles; random pressures on each muscle alone; and the 7 corners of the box that lie in $\mathcal{U}$.
    The solid outline is the convex hull of the 14 reference trajectories, and the dashed outline is the convex hull of the dynamic training positions without the first 4 samples, in which the robot was still leaving its last static position.
    B)~Excerpt of the dynamic training sequence: commanded pressures (top) and measured end-effector positions (bottom) for two ramps between random pressures, one ramp per muscle and one chirp.
    Brackets mark the three groups of segments, dark vertical lines the boundaries between the groups and light vertical lines the other segment boundaries.
    }}
    {\begin{tikzpicture}
  \def\trainingdata{figures/training_data_data}
  \def\trainingfont{\fontsize{10}{12}\selectfont}
  \def\trainingpanel{40mm}%
  \def\trainingstrip{17mm}%
  \definecolor{trainingaxis}{HTML}{52514E}
  \definecolor{traininggrid}{HTML}{E4E3DF}
  \definecolor{trainingrandom}{HTML}{B5B4AE}
  \definecolor{trainingink}{HTML}{222222}
  \definecolor{trainingy}{HTML}{7D7C76}
  \definecolor{trainingmuscleone}{HTML}{6250D6}
  \definecolor{trainingmuscletwo}{HTML}{D55181}
  \definecolor{trainingmusclethree}{HTML}{008300}
  \pgfplotsset{
    training axes/.style={
      scale only axis,
      axis x line=bottom, axis y line=left,
      axis line style={-, draw=trainingaxis, line width=0.5pt},
      tick style={draw=trainingaxis, line width=0.5pt},
      tick align=outside, major tick length=1mm,
      grid=major, major grid style={draw=traininggrid, line width=0.4pt},
      tick label style={font=\trainingfont},
      label style={font=\trainingfont},
      clip=false,
    },
    muscle one/.style={trainingmuscleone, line width=0.6pt, line join=round},
    muscle two/.style={trainingmuscletwo, line width=0.6pt, line join=round, dash pattern=on 3pt off 1.5pt},
    muscle three/.style={trainingmusclethree, line width=0.6pt, line join=round, dash pattern=on 2.2pt off 1pt on 0.6pt off 1pt},
    mark one/.style={mark=triangle*, mark size=0.9pt, mark options={solid, draw=trainingmuscleone, line width=0.1pt, fill=trainingmuscleone}},
    mark two/.style={mark=square*, mark size=0.7pt, mark options={solid, draw=trainingmuscletwo, line width=0.1pt, fill=trainingmuscletwo}},
    mark three/.style={mark=*, mark size=0.7pt, mark options={solid, draw=trainingmusclethree, line width=0.1pt, fill=trainingmusclethree}},
    position x/.style={trainingink, line width=0.6pt, line join=round},
    position y/.style={trainingy, line width=0.6pt, line join=round, dash pattern=on 3pt off 1.5pt},
    hull reference/.style={trainingink, line width=0.7pt, line join=round},
    hull dynamic/.style={trainingink, line width=0.7pt, line join=round, dash pattern=on 3pt off 1.5pt},
    random mark/.style={only marks, mark=*, mark size=0.5pt, mark options={draw=trainingrandom, line width=0.1pt, fill=trainingrandom}},
    corner mark/.style={only marks, mark=diamond*, mark size=1.8pt, mark options={draw=white, line width=0.3pt, fill=trainingink}},
    family/.style={restrict expr to domain={\thisrow{family}}{#1:#1}},
    training legend/.style={
      legend to name=#1,
      legend cell align=left,
      legend style={font=\trainingfont, draw=none, /tikz/every even column/.append style={column sep=3.5mm}},
    },
  }
  \def\trainingmusclelabel#1#2#3#4{%
    \node[font=\trainingfont, trainingink, anchor=#2, inner sep=0.5mm] (musclelabel) at (#1) {\hspace{2.6mm}#4};
    \path plot[only marks, #3] coordinates {([xshift=1.6mm, yshift=0.15mm]musclelabel.west)};
  }
  \tikzset{
    segment line/.style={draw=trainingaxis!55, line width=0.4pt},
    group line/.style={draw=trainingaxis, line width=0.6pt},
  }
  \def\traininggroup#1#2#3{%
    \draw[trainingaxis, line width=0.5pt]
      ([xshift=0.5mm, yshift=1.2mm]axis cs:#1,2.5) -- ++(0pt,1.2mm)
      -| ([xshift=-0.5mm, yshift=1.2mm]axis cs:#2,2.5);
    \path ([yshift=2.4mm]axis cs:#1,2.5) -- node[font=\trainingfont, trainingink, anchor=south, inner sep=0.5mm]
      (grouplabel) {#3} ([yshift=2.4mm]axis cs:#2,2.5);
    \coordinate (groupbase) at (grouplabel.base);
  }

  \begin{axis}[
    training axes,
    name=panelA,
    width=\trainingpanel, height=\trainingpanel,
    xmin=-80, xmax=80, ymin=-80, ymax=80,
    xtick={-50,0,50}, ytick={-50,0,50},
    xticklabels={$-$50,0,50}, yticklabels={$-$50,0,50},
    xlabel={$\mathrm{x}$ [\unit{\milli\metre}]},
    ylabel={$\mathrm{y}$ [\unit{\milli\metre}]},
    ylabel shift=-2mm,
    training legend=trainingdatalegendA,
    legend columns=2,
  ]
    \addplot[random mark, family=1, forget plot] table[x=x, y=y] {\trainingdata/static.dat};
    \addplot[only marks, mark one, family=2, forget plot] table[x=x, y=y] {\trainingdata/static.dat};
    \addplot[only marks, mark two, family=3, forget plot] table[x=x, y=y] {\trainingdata/static.dat};
    \addplot[only marks, mark three, family=4, forget plot] table[x=x, y=y] {\trainingdata/static.dat};
    \addplot[hull dynamic, forget plot] table[x=x, y=y] {\trainingdata/hull_dynamic.dat};
    \addplot[hull reference, forget plot] table[x=x, y=y] {\trainingdata/hull_reference.dat};
    \addplot[corner mark, family=5, forget plot] table[x=x, y=y] {\trainingdata/static.dat};
    \coordinate (muscleonelabel) at (axis cs:4,76);
    \coordinate (muscletwolabel) at (axis cs:-80,-60);
    \coordinate (musclethreelabel) at (axis cs:80,-60);
    \addlegendimage{random mark, mark size=1pt}\addlegendentry{Random}
    \addlegendimage{hull reference}\addlegendentry{Reference hull}
    \addlegendimage{corner mark}\addlegendentry{Corners}
    \addlegendimage{hull dynamic}\addlegendentry{Dynamic hull}
  \end{axis}

  \begin{axis}[
    training axes,
    name=panelBtop,
    at={(panelA.north east)}, anchor=north west, xshift=18mm,
    width=77mm, height=\trainingstrip,
    xmin=63.3, xmax=74, ymin=0, ymax=2.5,
    xtick={64,66,...,74}, ytick={0,1,2},
    xticklabels={},
    ylabel={Pressure [\unit{bar}]},
    ylabel style={at={(axis description cs:-0.105,0.5)}, anchor=south},
  ]
    \foreach \t in {65.0, 68.0, 69.33} {
      \edef\segmentline{\noexpand\draw[segment line] (axis cs:\t,0) -- (axis cs:\t,2.5);}
      \segmentline
    }
    \foreach \t in {66.67, 70.67} {
      \edef\segmentline{\noexpand\draw[group line] (axis cs:\t,0) -- (axis cs:\t,2.5);}
      \segmentline
    }
    \addplot[muscle one, const plot] table[x=t, y=u1] {\trainingdata/excerpt.dat};
    \addplot[muscle three, const plot] table[x=t, y=u3] {\trainingdata/excerpt.dat};
    \addplot[muscle two, const plot] table[x=t, y=u2] {\trainingdata/excerpt.dat};
    \traininggroup{63.3}{66.67}{Ramps}
    \traininggroup{66.67}{70.67}{Single-muscle ramps}
    \traininggroup{70.67}{74}{Chirp}
  \end{axis}

  \begin{axis}[
    training axes,
    name=panelBbottom,
    at={(panelBtop.south west)}, anchor=north west, yshift=-6mm,
    width=77mm, height=\trainingstrip,
    xmin=63.3, xmax=74, ymin=-55, ymax=55,
    xtick={64,66,...,74}, ytick={-50,0,50},
    yticklabels={$-$50,0,50},
    xlabel={Time [\unit{\second}]},
    ylabel={Position [\unit{\milli\metre}]},
    ylabel style={at={(axis description cs:-0.105,0.5)}, anchor=south},
    training legend=trainingdatalegendB,
    legend columns=3,
  ]
    \foreach \t in {65.0, 68.0, 69.33} {
      \edef\segmentline{\noexpand\draw[segment line] (axis cs:\t,-55) -- (axis cs:\t,55);}
      \segmentline
    }
    \foreach \t in {66.67, 70.67} {
      \edef\segmentline{\noexpand\draw[group line] (axis cs:\t,-55) -- (axis cs:\t,55);}
      \segmentline
    }
    \addplot[position x, forget plot] table[x=t, y=x] {\trainingdata/excerpt.dat};
    \addplot[position y, forget plot] table[x=t, y=y] {\trainingdata/excerpt.dat};
    \addlegendimage{muscle one}\addlegendentry{Muscle 1}
    \addlegendimage{muscle two}\addlegendentry{Muscle 2}
    \addlegendimage{muscle three}\addlegendentry{Muscle 3}
    \addlegendimage{position x}\addlegendentry{Position $\mathrm{x}$}
    \addlegendimage{position y}\addlegendentry{Position $\mathrm{y}$}
  \end{axis}

  \trainingmusclelabel{muscleonelabel}{west}{mark=triangle*, mark size=1.6pt, mark options={solid, draw=trainingmuscleone, line width=0.1pt, fill=trainingmuscleone}}{Muscle 1}
  \trainingmusclelabel{muscletwolabel}{north west}{mark=square*, mark size=1.2pt, mark options={solid, draw=trainingmuscletwo, line width=0.1pt, fill=trainingmuscletwo}}{Muscle 2}
  \trainingmusclelabel{musclethreelabel}{north east}{mark=*, mark size=1.2pt, mark options={solid, draw=trainingmusclethree, line width=0.1pt, fill=trainingmusclethree}}{Muscle 3}

  \node[font=\trainingfont\bfseries, anchor=base west, inner sep=0pt] at ([xshift=-11mm]panelA.north west |- groupbase) {A)};
  \node[font=\trainingfont\bfseries, anchor=base west, inner sep=0pt] at ([xshift=-17mm]panelBtop.north west |- groupbase) {B)};
  \coordinate (legendtop) at (current bounding box.south);
  \node[anchor=north, yshift=1mm] at (panelA.south |- legendtop) {\pgfplotslegendfromname{trainingdatalegendA}};
  \node[anchor=north, yshift=1mm] at (panelBbottom.south |- legendtop) {\pgfplotslegendfromname{trainingdatalegendB}};
\end{tikzpicture}%
}
\end{figure}
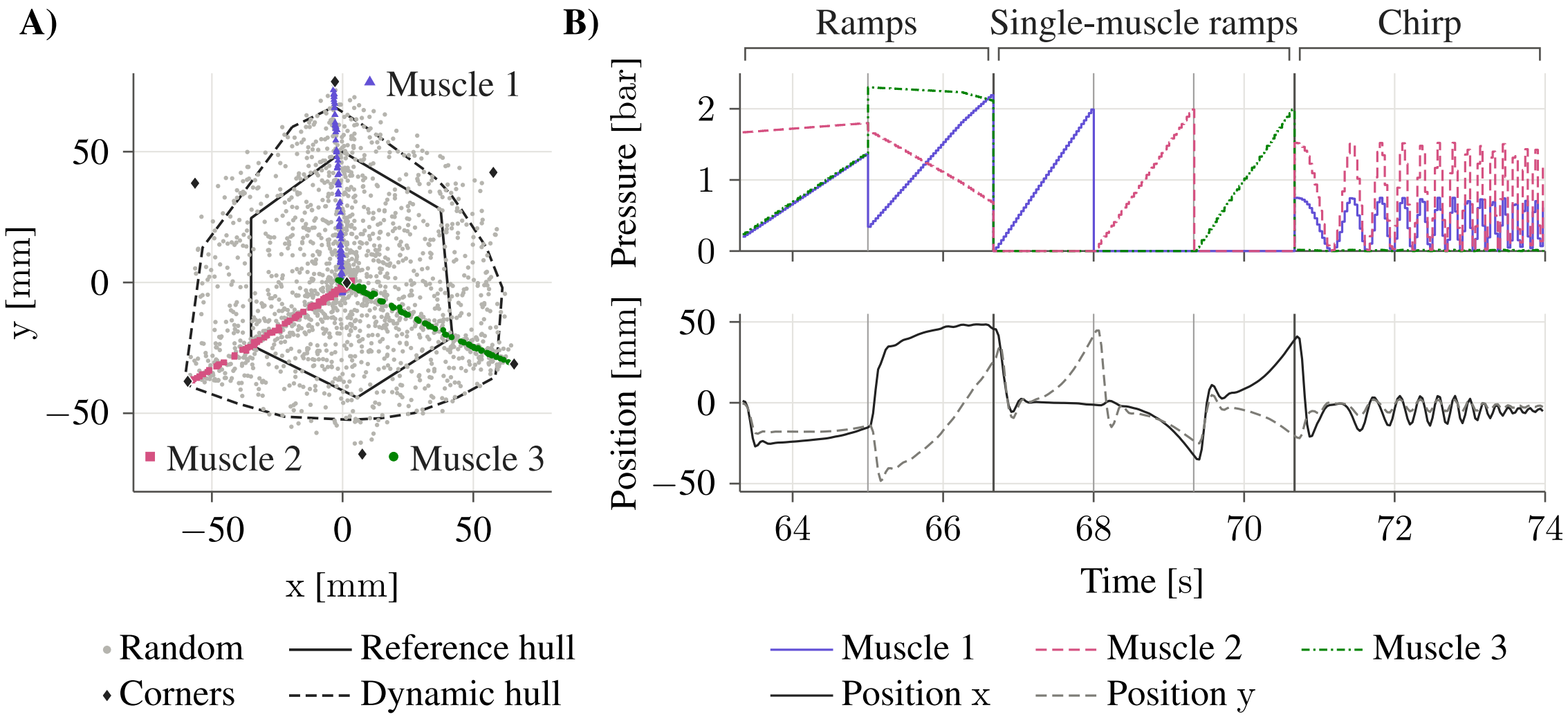

\paragraph{Lifting functions and delay.}
We tested the 16 sets of lifting functions of \tableref{tab:lifting-sets}, built from polynomials up to fourth order and from trigonometric, exponential and rational functions.
We chose the one that had the least prediction error in the collected training data, set 12.
It consisted of $p = 16$ functions of its coordinates $\mathrm{x}$ and $\mathrm{y}$ in meters:
the two coordinates, the monomials $\mathrm{x}^2$, $\mathrm{x}\mathrm{y}$, $\mathrm{y}^2$, $\mathrm{x}^3$, $\mathrm{y}^3$, $\mathrm{x}^4$ and $\mathrm{y}^4$, the trigonometric functions $\sin\mathrm{x}$, $\cos\mathrm{x}$, $\sin\mathrm{y}$, $\cos\mathrm{y}$, $\sin(\mathrm{x}+\mathrm{y})$ and $\cos(\mathrm{x}-\mathrm{y})$, and a constant.
\begin{table}[t]
  \floatconts
    {tab:lifting-sets}
    {\caption{Tested sets of lifting functions.
    Every set holds the coordinates $\mathrm{x}$ and $\mathrm{y}$, and a tick marks a group of further functions.
    A function in a cell marks the only member of its group in that set.
    The shaded set 12 is the lifting used in this paper.
    Other functions: ${}^\mathrm{a}$$\mathrm{x}\sin\mathrm{y}$, $\mathrm{y}\cos\mathrm{x}$;
    ${}^\mathrm{b}$$2\mathrm{x}^2-1$, $2\mathrm{y}^2-1$, $4\mathrm{x}^3-3\mathrm{x}$, $4\mathrm{y}^3-3\mathrm{y}$;
    ${}^\mathrm{c}$$\mathrm{x}/(1+\mathrm{x}^2)$, $\mathrm{y}/(1+\mathrm{y}^2)$;
    ${}^\mathrm{d}$$\sin 2\mathrm{x}$, $\cos 2\mathrm{x}$, $\sin 2\mathrm{y}$, $\cos 2\mathrm{y}$;
    ${}^\mathrm{e}$$\sin\mathrm{x}\cos\mathrm{y}$, $\cos\mathrm{x}\sin\mathrm{y}$, $\sin\mathrm{x}\sin\mathrm{y}$.}}
    {\small\setlength{\tabcolsep}{3.5pt}%
    \newcommand{\x}{\mathrm{x}}\newcommand{\y}{\mathrm{y}}\newcommand{\ok}{$\checkmark$}%
    \begin{tabular}{rcccccccccccccc}
      \hline
      Set & $\x^2\!,\y^2$ & $\x\y$ & $\x^3\!,\y^3$ & $\x^2\y,\x\y^2$ & $\x^4\!,\y^4$ & \begin{tabular}{@{}c@{}}$\x^3\y,\x^2\y^2\!,$\\$\x\y^3$\end{tabular} & $\sin$ & $\cos$ & \begin{tabular}{@{}c@{}}$\sin(\x{+}\y)$,\\$\cos(\x{-}\y)$\end{tabular} & $e^\x\!,e^\y$ & $1$ & Other & $p$ \\
      \hline
       1 & \ok & \ok & \ok &     &     &     &     &     &     &     &     &     &  7 \\
       2 & \ok &     &     &     &     &     & \ok & \ok &     &     &     &     &  8 \\
       3 & \ok & \ok & \ok &     &     &     &     &     &     & \ok &     &     &  9 \\
       4 & \ok &     & \ok &     &     &     & \ok & \ok &     &     &     &     & 10 \\
       5 & \ok &     & \ok &     &     &     & \ok & \ok &     & \ok &     &     & 12 \\
       6 & \ok &     & \ok &     &     &     & \ok & \ok &     & \ok & \ok &     & 13 \\
       7 & \ok & \ok & \ok & \ok &     &     & \ok & \ok &     & \ok &     &     & 15 \\
       8 &     &     &     &     &     &     &     &     & \ok &     &     & a   &  6 \\
       9 & \ok & \ok & \ok &     &     &     &     &     &     & \ok & \ok &     & 10 \\
      10 & \ok & \ok &     & \ok &     &     & \ok & \ok &     &     & \ok &     & 12 \\
      11 & \ok & \ok & \ok & \ok & \ok & \ok & \ok & \ok &     &     & \ok &     & 19 \\
      \rowcolor[gray]{0.88}
      12 & \ok & \ok & \ok &     & \ok &     & \ok & \ok & \ok &     & \ok &     & 16 \\
      13 & \ok & \ok &     &     &     &     & \ok &     &     &     & \ok & b   & 12 \\
      14 & \ok & \ok &     &     &     & $\x^2\y^2$ & $\sin\x$ & $\cos\y$ & &   & \ok & c   & 11 \\
      15 & \ok & \ok &     &     &     &     & \ok & \ok &     &     & \ok & d   & 14 \\
      16 & \ok & \ok & \ok & \ok &     &     &     &     &     &     & \ok & e   & 13 \\
      \hline
    \end{tabular}}
\end{table}

We fitted the model for each delay from $d = 1$ to $d = 20$ and compared the one-step position error on the dynamic validation data.
We chose $d = 6$, the first delay after which this error stopped decreasing noticeably: it fell by \qty{2}{\percent} from $d = 5$ to $d = 6$, and each further delay changed it by at most approximately \qty{1}{\percent}.

\paragraph{Settings.}
Both regressions of nLQR used ridge regularization, with $\lambda = 10^{-7}$ for the Koopman model and $\lambda_\mathrm{s} = 10^{-8}$ for the static inverse model.
The static inverse model used 100 k-means centers with a width of \mbox{$\sigma = 0.99$} in normalized coordinates.
Tuning over 150 candidate gains gave \mbox{$\matr{R} = \mathrm{diag}(0.169, 0.181, 0.117)$} for nLQR.
kMPC used a margin of $\varepsilon = \qty{0.001}{bar}$.
rLQR used positions in metres and pressures in bar, $\matr{Q}_\mathrm{r} = \matr{I}$, and \mbox{$\matr{R}_\mathrm{r} = \mathrm{diag}(0.000789, 0.000803, 0.000762)$}.

\paragraph{Trajectories and test protocol.}
The spirals and the figure-eights each ran in a horizontal and a vertical version, rotated by \qty{90}{\degree}, to test both axes, and the spirals also sweep a range of radii.
The set holds a 6-spike and a 3-spike star, each started from three spikes \qty{120}{\degree} apart.
Approach and hold phases remain the same at all speeds.
We set the origin once per session at the settled rest position.
The safety layer vented the robot and voided the run if, for example, the position left a radius of \qty{75}{\milli\metre} or jumped by more than \qty{40}{\milli\metre} between samples, the input chattered, or the tracking error stayed above \qty{20}{\milli\metre} for \qty{1}{\second}.
The per-step controller time also gave the missed deadlines of the \qty{30}{\hertz} loop.

\end{document}